\documentclass[11pt]{article}
\usepackage[preprint]{acl}
\usepackage{times,latexsym}
\usepackage[T1]{fontenc}
\usepackage{microtype,inconsolata,graphicx,booktabs,amsmath,amssymb,xcolor}
\definecolor{ink}{HTML}{213F61}
\definecolor{accent}{HTML}{00695F}
\newcommand{\authornames}{Ming Xu, Yiding Sun, Lingxiang Hu, Linfang Shang, Ning Zheng, Wei Xu}
\hypersetup{pdftitle={SelfLoop-RL: Separating Accuracy Gains from Token Savings in Looped Language Models},pdfauthor={\authornames},citecolor=ink,linkcolor=ink,urlcolor=ink}
\newcommand{\method}{SelfLoop-RL}
\newcommand{\hi}[1]{\textcolor{accent}{\textbf{#1}}}
\newcommand{\closemark}{\texttt{</think>}}
\newcommand{\clip}{\operatorname{clip}}
\newcommand{\KL}{\operatorname{KL}}
\title{SelfLoop-RL: Separating Accuracy Gains from Token Savings\\ in Looped Language Models}
\author{\authornames \\
  Tencent \\
  {\small\texttt{\{flemingxu,emanuelsun,lingxianghu,faelynshang,yodazheng,davidxu\}@tencent.com}}}
\begin{document}
\renewcommand{\dbltopfraction}{.85}
\setcounter{dbltopnumber}{1}
\raggedbottom
\maketitle
\begin{abstract}
Shorter reasoning traces can improve accuracy and reduce inference cost, but do these gains come from the same problems? We find that the problems driving accuracy gains are largely distinct from those driving token savings, and that a common evaluation practice obscures this split: reusing a baseline response to both group problems by budget exhaustion and score accuracy adds a within-baseline term that can reverse the apparent sign below the limit. We study this with \method{}, which rewards shorter verified solutions at fixed recurrent depth. On MATH-500 at 4,096 tokens, an independent baseline anchor identifies 110 problems where Ouro-2.6B gains 18.64 percentage points; the other 390 provide 72\% of tokens saved with a $-0.13$-point accuracy change. Overall gain is 4.0 points under sampling (0.8 to 4.0 across two greedy runs). At 16,384 tokens, the trained model uses 31.7\% fewer tokens and scores 1.8 points lower. Updating only a recurrence adapter on a frozen Qwen4-35B-A3B backbone shows the converse: short-budget gains with little length change. Together, these results separate who gains, who saves tokens, and which gains survive larger budgets.
\end{abstract}
\suppressfloats[t]
\section{Introduction}
A walker covers four miles every third day. What is the least distance she can walk in February? On this MATH-500 problem, Ouro-2.6B spends all 4,096 tokens debating the starting day. After post-training it lists days $3,6,\ldots,27$ and answers 36 miles in 661 tokens. Here, saving tokens and gaining a correct answer look like the same event.

A decimal conversion tells a different story. Both policies reduce a fraction to $672/10^7$. The original writes $0.0000672$; the shorter response drops a zero. A shorter trace can cost an answer. How often does this happen on problems the original model could already finish?

\begin{figure*}[t]
\centering
\includegraphics[width=.98\textwidth]{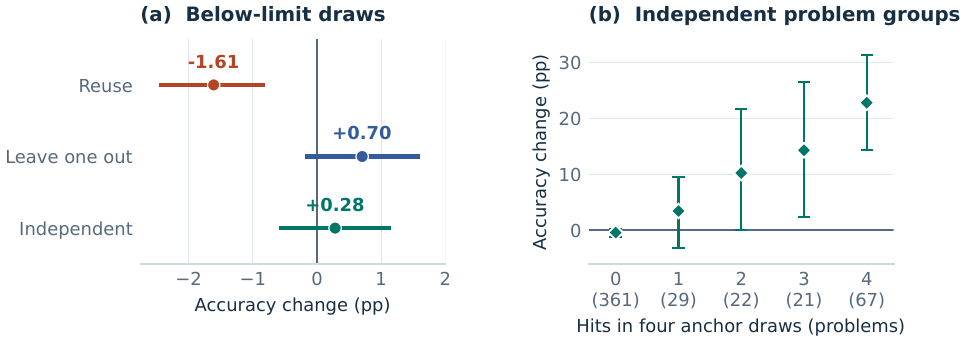}
\caption{\textbf{Changing the baseline used for scoring changes the diagnosis.} Ouro-2.6B on MATH-500, four draws per stream at 4K. Left: estimated accuracy change on below-limit draws. Reuse and leave-one-out use exactly the same group labels. Their difference is the same-model comparison in Eq.~\ref{eq:identity}. Right: when separate baseline draws define problem groups, the largest gains occur on frequent cap hits. Whiskers are 95\% problem bootstrap intervals.}
\label{fig:bias}
\end{figure*}

Length-shaping methods commonly evaluate shorter traces under a fixed limit \citep{overthink,kimi,lone,arora2025,shorter}, often sorting problems by whether the baseline hit the cap. In our first greedy MATH-500 run, all 36 new solves come from the 94 problems where Ouro-2.6B hit the limit, while the other 406 lose ten answers. Yet comparing two draws from the \emph{same unchanged model} often recovers the same split: a response that defines a group is a poor control for scoring it. Under four-draw sampling, holding out the labeling draw flips Ouro-2.6B's below-limit estimate from $-1.61$ to $+0.70$ pp (Figure~\ref{fig:bias}).

We study this problem with \method{}. Looped models apply a shared stack repeatedly per token \citep{ut,recur,ouro}; skipping a pass alters the next-token predictor, whereas writing one token less saves every pass at that position. Keeping four passes fixed on Ouro isolates output length as a deployment choice without assuming that omitted steps move into hidden states.

Our analysis makes two distinctions. First, a \emph{response} that ends early is not necessarily a \emph{problem} that usually fits: we derive an exact reuse check and use separate baseline draws to group problems (\S\ref{sec:bias}). Second, a fixed-limit gain need not survive more room: we track the same problem groups across budgets (\S\ref{sec:depth}).

In the sampled 4K comparison, 22\% of problems deliver slightly more than the entire net accuracy gain, while the other 78\% supply most token savings. As the limit grows, the baseline catches up while savings expand. We ablate the reward on Ouro-1.4B (\S\ref{sec:method}) and test transfer to dense Qwen3-1.7B, GSM8K, Python code, and a frozen-backbone Qwen4-35B-A3B recurrence adapter (\S\ref{sec:transfer}); code and checkpoints are in Appendix~\ref{app:release}.

\section{Measuring gains without reusing the baseline}
\label{sec:bias}
For a given output limit, let $B_{ij}$ indicate whether baseline draw $j$ solves problem $i$, and let $H_{ij}$ indicate that it reaches the limit. Write $\bar S_i$ for the trained policy's mean correctness on separate draws. We want to know whether the change in success probability is larger on problems that frequently exhaust the budget. This is a comparison of policies, not the causal effect of cutting a response short.

\subsection{A placebo hidden in the comparison}
For each of $K\geq2$ baseline draws, form two estimates of the change in accuracy:
\begin{align}
 D^{\rm reuse}_{ij}&=\bar S_i-B_{ij},\\
 D^{\rm out}_{ij}&=\bar S_i-\bar B_{i,-j},
\end{align}
where $\bar B_{i,-j}$ averages the other $K-1$ baseline draws. In both cases, the group label is $H_{ij}$. Let $\langle\cdot\rangle_h$ average over the same problem--draw pairs with $H_{ij}=h$. Subtraction gives
\begin{equation}
\label{eq:identity}
\langle D^{\rm reuse}-D^{\rm out}\rangle_h
=\langle\bar B_{i,-j}-B_{ij}\rangle_h.
\end{equation}
The right side compares the baseline to itself. It contains no trained responses. For any policies evaluated against the same baseline draws, the shift is identical, even if the policies differ substantially. Averaging over both groups cancels the shift exactly: each baseline draw appears once directly and $K-1$ times with weight $1/(K-1)$.

Why does the sign change? Consider a problem whose baseline sometimes runs out of space. If its capped attempts are less often correct, using one of those attempts as the control makes a fresh attempt look better. The reverse happens below the cap. With conditionally independent draws, the expected shift for this problem is $p_i-p_{ih}$, where $p_i$ is baseline accuracy and $p_{ih}$ is accuracy given cap status $h$. This is regression towards the mean \citep{regression}. The identity is algebraic; interpreting the held-out draw as a fresh control additionally requires exchangeability and independence given the problem.

\paragraph{Draws versus problems.}
Leave-one-out scoring estimates a draw-weighted contrast. A problem that hits the cap once in four draws contributes once to the hit group and three times to the other. To obtain disjoint problem groups, we generate a separate set of baseline responses, the \emph{anchor}. We count its cap hits per problem and never score those responses in the primary comparison. This estimates performance conditional on an observed count, not on an exactly known difficulty or cap probability.

\begin{table*}[t]
\centering\small
\setlength{\tabcolsep}{3pt}
\begin{tabular*}{\textwidth}{@{\extracolsep{\fill}}lrrrrrrr@{}}
\toprule
 & & \multicolumn{2}{c}{Accuracy (\%)} & & \multicolumn{2}{c}{Mean output tokens} & \\
\cmidrule(lr){3-4}\cmidrule(lr){6-7}
Anchor hits & Problems & Base & Staged & Change in pp [95\% CI] & Base & Staged & Share saved\\
\midrule
0 or 1 & 390 & 97.63 & 97.50 & $-0.13\;[-0.98,0.67]$ & 1,641 & 1,058 & \hi{72.3\%}\\
2 to 4 & 110 & 41.14 & 59.77 & $+18.64\;[12.50,24.77]$ & 3,901 & 3,108 & 27.7\%\\
\midrule
All & 500 & 85.20 & 89.20 & $+4.00\;[2.40,5.65]$ & 2,139 & 1,509 & 100\%\\
\bottomrule
\end{tabular*}
\caption{\textbf{The problems that add correct answers differ from those that save most tokens.} Independent anchor, sampled 4K evaluation of Ouro-2.6B on MATH-500. The final column divides each group's total net savings by the total across all problems. It is not the percentage reduction within that group.}
\label{tab:anchor}
\end{table*}

\subsection{Evaluation design}
We compare Ouro-2.6B-Thinking (Base) to its two-stage update (Staged; Section~\ref{sec:method}). For each MATH-500 problem \citep{mathfive} we draw four anchor responses and four fresh responses per policy. We use a 4,096-token limit, temperature 0.6, top-$p$ 0.95 and distinct request seeds. We average correctness over draws, not success on the best of four. Length includes answers and errors.

We report paired differences in percentage points (pp) and 95\% percentile intervals from 10,000 problem bootstrap draws \citep{dror}. We keep all responses and budgets for each problem together and recompute group denominators on every draw. Intervals describe problem variation for fixed checkpoints, not training variance. Appendix~\ref{app:eval} details grading and sample selection.

\subsection{What changes when we hold out the score?}
\label{sec:results}
\paragraph{Same responses, different accounting.}
Among the 2,000 baseline evaluation draws, 400 hit the cap. Reusing them for scoring gives $+26.44$ pp on hits and $-1.61$ pp on non-hits. Holding the labels fixed and scoring the other three draws gives $+17.19$ and $+0.70$ pp. The baseline-only term in Eq.~\ref{eq:identity} is therefore $+9.25$ and $-2.31$ pp. In particular, it exceeds the apparent loss below the cap. Labeling each draw with a separate anchor draw instead gives $+18.69$ and $+0.28$ pp (Figure~\ref{fig:bias}). The overall gain remains $+4.00$ pp throughout.

The effect is not confined to this checkpoint. On a 240-problem development panel, comparing one baseline draw to another from the same unchanged model gives a gain on hits and a loss on non-hits in 11 of 12 ordered pairs for Ouro-2.6B, 8 of 12 for Ouro-1.4B and 6 of 12 for dense Qwen3-1.7B \citep{qwen}. These pairs reuse draws and are not independent trials. Holding out the score does not guarantee a favorable result: the aggressively shortened 1.4B policy still loses 4.31 pp below the cap (Appendix~\ref{app:checks}).

\paragraph{What the correction cannot change.}
For a common set of labels and baseline draws, subtracting the same placebo term from every policy preserves their ranking within each group. It can reverse the sign of a gain over Base, but cannot make a weaker policy outrank a stronger one. This property holds for any grouping rule applied to one baseline draw, not just hitting a length limit. It need not hold if we redefine the groups for each policy.

\paragraph{Where the gains and savings accrue.}
We classify a problem as high frequency if at least two of four anchor draws hit the cap. The 110 high-frequency problems contribute $0.22\times18.64\approx4.10$ pp to the overall gain; the other 390 contribute $-0.10$ pp (Table~\ref{tab:anchor}). The difference between group gains is 18.76 pp [12.56, 25.05]. But the high-frequency group also contains 87.5\% of baseline errors. Equal proportional error reduction would already put 3.50 of the 4.00 points there (Appendix~\ref{app:eval}). Concentration alone is not evidence of learned routing.

Staged saves more tokens \emph{per problem} in the high-frequency group (793 versus 584). Nevertheless, the larger low-frequency group accounts for 72.3\% [66.6, 77.9] of aggregate savings. Its mean output falls by 35.6\%. These are net effects: even in this group, 14 problems improve and 12 worsen in four-draw accuracy.

\paragraph{How stable is the split?}
The high-frequency advantage persists across all four possible thresholds and when we swap the roles of the two baseline streams (Appendix~\ref{app:checks}). One diagnostic warrants caution. Comparing the last two baseline evaluation draws with the first two gives $-1.41$ pp $[-2.53,-0.38]$ in the low-frequency group, although the overall interval includes zero. This imbalance limits claims about small effects. We neither subtract it from the policy contrast nor interpret an interval containing zero as evidence of equivalence.

\begin{table*}[t]
\centering\small
\setlength{\tabcolsep}{3pt}
\begin{tabular*}{\textwidth}{@{\extracolsep{\fill}}llrrrrrrrr@{}}
\toprule
 & & \multicolumn{2}{c}{MATH-500 4K} & \multicolumn{2}{c}{MATH-500 8K} & \multicolumn{2}{c}{AIME 4K} & \multicolumn{2}{c}{AIME 8K}\\
\cmidrule(lr){3-4}\cmidrule(lr){5-6}\cmidrule(lr){7-8}\cmidrule(l){9-10}
ID & Reward & Acc. & Tokens & Acc. & Tokens & Acc. & Tokens & Acc. & Tokens\\
\midrule
A0 & Correctness only & 84.4 & 2,099 & 87.8 & 2,799 & 21.67 & 3,878 & 28.33 & 6,989\\
A1 & Relative & 86.6 & 1,818 & 89.6 & 2,314 & 21.67 & 3,738 & 30.00 & 6,504\\
A2 & Absolute & 86.6 & 1,659 & \hi{90.2} & 2,149 & 25.00 & 3,716 & \hi{33.33} & 6,313\\
A3 & Relative + absolute & \hi{87.0} & 1,773 & 89.6 & 2,228 & 23.33 & 3,783 & 30.00 & 6,427\\
A4 & Both + closure, narrow & 84.2 & 1,792 & 88.2 & 2,267 & 23.33 & 3,686 & 31.67 & 6,473\\
A5 & Both + closure, wide & 85.2 & \hi{1,621} & 88.2 & \hi{2,084} & 21.67 & \hi{3,644} & 30.00 & \hi{6,114}\\
A6 & A5 + DCSD & 85.0 & 1,785 & 87.2 & 2,286 & \hi{30.00} & 3,783 & 30.00 & 6,702\\
\bottomrule
\end{tabular*}
\caption{\textbf{The shortest policy is not the most accurate.} Seven Ouro-1.4B runs use the same initial weights, prompt order and 30-round schedule. A1--A3 score all correct responses by length, including unclosed ones. A4 and A5 differ only in ramp width. Bold marks the highest accuracy (\%) or shortest mean, not significance.}
\label{tab:ablation}
\end{table*}

\section{Training shorter responses at fixed depth}
\label{sec:method}
\method{} changes how the model spends output tokens without introducing a test-time controller. We keep Ouro's shared stack at $T=4$ passes per token during rollout and deployment. The policy itself predicts when to emit \closemark{}. No prompt specifies a desired length.

\paragraph{Which responses compete?}
For each of $P$ math problems in a training round, we sample $K$ responses. Let $c_i$ denote verified correctness, $e_i$ the presence of \closemark{}, and $\ell_i$ the number of thinking tokens for response $i$ in a group. Correctness and closure are different: a verifier can recover an answer even when the thinking span never closes. In the default recipe, only closed, correct responses form the comparison set $S$.

We combine a relative length score $z_i$ and an absolute penalty $a_i$:
\begin{align}
 z_i &= \clip_{[-1.5,1.5]}\!\left(\frac{\ell_i-\mu_S}{\sigma_S+50}\right),\\
 a_i &= \clip_{[0,1]}\!\left(\frac{\ell_i-L_0}{W}\right).
\end{align}
Here $\mu_S$ and $\sigma_S$ are the population mean and standard deviation of lengths in $S$. We set $z_i=0$ for $|S|<2$. The offset of 50 tokens limits the effect of small differences. The absolute penalty starts at $L_0$ and saturates at $L_0+W$. With $s_i=1-\alpha z_i-\beta a_i$, the reward is
\begin{equation}
 R_i=\begin{cases}
 0 & c_i=0,\\
 u & c_i=1,\ e_i=0,\\
 \clip_{[r,r_{\max}]}(s_i) & c_i=e_i=1.
 \end{cases}
\end{equation}
The fixed value $u$ can exceed the floor $r$: closure is not a strict ranking constraint.

\paragraph{When does length matter?}
We center and usually standardize rewards within each group. If exactly one response earns a positive reward $v$, its standardized advantage is $\sqrt{K-1}$ in the limit of a vanishing stabilizer, independent of $v$. The others each receive $-1/\sqrt{K-1}$. In this case changing the ramp has almost no direct effect on the update. When multiple responses solve the same problem, their relative rewards can instead distinguish shorter solutions. Even a group of all correct answers can then supply a training signal. We do not differentiate through the discrete lengths.

\paragraph{Optimization and checkpoints.}
We use a clipped group-relative policy update \citep{grpo}, averaging over response tokens within a minibatch \citep{dapo}. The training pool mixes 4,200 MATH training problems \citep{mathset} with 1,800 DAPO problems. Each Ouro-2.6B stage uses 30 rounds of eight prompts and six responses per prompt. The second stage restarts the prompt order and tightens both the reward and the rollout limit. We call the resulting checkpoints Single and Staged. Neither uses a teacher. Separate experiments test an auxiliary loss that matches the next-token distributions of a deeper and a shallower pass of the same model (DCSD). Appendix~\ref{app:train} gives the full schedules.

\begin{table*}[t]
\centering\small
\setlength{\tabcolsep}{3pt}
\begin{tabular*}{\textwidth}{@{\extracolsep{\fill}}llrrrrrrr@{}}
\toprule
 & & \multicolumn{2}{c}{Accuracy (\%)} & & & \multicolumn{2}{c}{Output tokens} & \\
\cmidrule(lr){3-4}\cmidrule(lr){7-8}
Suite & Limit & Base & Staged & Wins/losses & Change in pp [95\% CI] & Base & Staged & Saved\\
\midrule
MATH-500 & 4K original & 85.2 & 89.2 & 36/16 & $+4.0\;[1.2,6.8]$ & 2,042 & 1,484 & 27.3\%\\
 & 4K repeat & 86.6 & 87.4 & 29/25 & $+0.8\;[-2.0,3.6]$ & 2,070 & 1,508 & 27.1\%\\
 & 8K & 90.8 & 90.0 & 19/23 & $-0.8\;[-3.4,1.8]$ & 2,629 & 1,810 & 31.2\%\\
 & 16K & 92.4 & 90.6 & 16/25 & $-1.8\;[-4.4,0.6]$ & 3,222 & 2,202 & 31.7\%\\
\midrule
AIME & 4K original & 28.33 & 38.33 & 9/3 & $+10.0\;[-1.7,21.7]$ & 3,914 & 3,521 & 10.0\%\\
 & 8K & 41.67 & 48.33 & 8/4 & $+6.7\;[-5.0,18.3]$ & 6,843 & 5,602 & 18.1\%\\
 & 16K & 48.33 & 48.33 & 6/6 & $0.0\;[-11.7,11.7]$ & 10,749 & 8,283 & 22.9\%\\
\bottomrule
\end{tabular*}
\caption{\textbf{Greedy comparisons of the same Ouro-2.6B checkpoints.} Wins and losses count problems solved by Staged alone and Base alone. The 4K repeat uses the evaluation setup of the longer runs. Intervals resample paired problems, not runs. AIME comprises 60 development problems; a tie in totals need not mean the same answers.}
\label{tab:greedy}
\end{table*}

\subsection{What does the full reward add?}
\label{sec:ablation}
To separate reward choices from stage schedules, we start seven runs from the original Ouro-1.4B checkpoint. We fix prompt order (seed 42), rollout cap (2,560), batch size ($8\times6$), optimizer and evaluation round (30). This matches training opportunities, not realized token counts or sampled responses. These runs are separate from the released checkpoints.

\paragraph{A simple penalty is competitive.}
At 8K, the absolute term alone (A2) saves 650 tokens per MATH problem relative to correctness-only training (A0) and gives the highest observed score, 90.2\%. The difference is 25 wins against 13 losses (two-sided exact McNemar $p=0.073$). Adding the relative term (A3) gives the highest 4K MATH score but not the highest 8K score. The experiment offers no consistent accuracy argument for combining all terms.

\paragraph{The full reward favors brevity.}
A5 gives the shortest mean in every column pair of Table~\ref{tab:ablation}. At 8K on MATH it saves 715 tokens versus A0 with 24 wins and 22 losses. Relative to A2 it saves only 65 more tokens and loses ten answers net. Widening the ramp alone (A4 to A5) saves 171 and 183 tokens at 4K and 8K, with accuracy changes of $+1.0$ and $0.0$ pp. DCSD (A6) adds five net AIME solves at 4K but none at 8K. These contrasts come from one run per arm and do not identify the optimal 2.6B reward.

\section{What survives a larger budget?}
\label{sec:depth}
We now give \emph{both} policies more output tokens, without forcing an answer or changing recurrent depth. We decode greedily at 4,096, 8,192 and 16,384 tokens (4K, 8K and 16K). These runs measure performance at each limit; the longer runs are new generations, not continuations of saved prefixes.

\subsection{Savings replicate better than score gains}
On MATH-500 the first 4K greedy run and the sampled comparison happen to have the same aggregate scores, 85.2\% and 89.2\%. Their lengths, individual outcomes and uncertainty differ. Repeating greedy evaluation with the long-budget setup gives 86.6\% and 87.4\% (Table~\ref{tab:greedy}). The two runs save nearly the same number of tokens per problem, 558 and 562, but the second gains only four answers net rather than twenty. We retain both runs. The setup changed in several respects, including sharding and context allocation, so we cannot attribute the discrepancy to one cause.

The original policy benefits more from additional room. Of the 36 original 4K wins, Base solves 22 at 8K and 26 at 16K; Staged solves 25 at each larger budget. At 16K, Staged saves 1,020 tokens per problem [719, 1,322] but answers nine fewer problems correctly. The confidence interval allows a loss of over four points. On the 400 MATH problems outside the development panel, the 16K difference is $-3.25$ pp (11 wins, 24 losses). The results do not establish lossless compression.

\paragraph{The scoring rule changes the question.}
A capped response can contain a correct answer. Requiring a verified answer, a closed thinking span and a response shorter than the limit changes the 4K repeat from $+0.8$ to $+8.2$ pp (78.0\% versus 86.2\%). At 16K the stricter scores are 91.2\% and 90.2\%. The stricter metric rewards delivering a finished response; the primary one credits a recoverable answer. Neither tests every intermediate step.

\begin{figure*}[t]
\centering
\includegraphics[width=.98\textwidth]{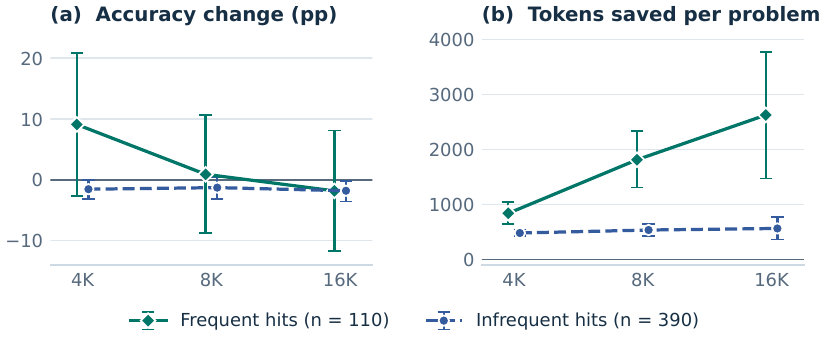}
\caption{\textbf{Keep the problems fixed as the budget grows.} The same independent 4K anchor defines both groups at every greedy limit, including the 4K repeat. Left: Staged minus Base accuracy. Right: Base minus Staged tokens per problem. The additional savings at 16K come mainly from the 110 frequent-hit problems. Lines connect observed means; bars are paired 95\% problem bootstrap intervals.}
\label{fig:budgets}
\end{figure*}

\subsection{Following the same problems across budgets}
If we formed new groups at 16K, the comparison would mix a change in budget with a change in membership. Instead we freeze the two groups in Table~\ref{tab:anchor} and use the 4K repeat as the starting point for the greedy sweep (Figure~\ref{fig:budgets}).

On frequent-hit problems the observed accuracy advantage falls from $+9.09$ to $-1.82$ pp. The paired interval for this change spans $[-23.73,1.79]$ pp. On infrequent-hit problems the 16K difference is also negative ($-1.79$ pp $[-3.54,-0.25]$; two wins and nine losses). The near-zero sampled contrast at 4K does not extend to every decoding setting.

Mean savings on frequent-hit problems rise from 841 to 2,631 tokens, a difference of 1,790 [739, 2,849]. On the other problems, savings rise by only 83 tokens $[-84,252]$. Thus the small group that supplies most of the 4K score gain also supplies most of the \emph{additional} savings as the limit grows. Its share of total savings rises from 33\% to 57\% in the greedy sweep.

\paragraph{Competition math.}
The AIME baseline reaches 29/60 at 16K. Staged reaches that count at 8K with 5,602 tokens per problem versus 10,749 for Base at 16K. This comparison across budgets suggests a possible deployment choice, not equal expected accuracy. Even at the same 16K limit, twelve problems switch correctness and the paired interval spans more than 23 pp.

\subsection{Does a larger training budget help?}
Ouro-1.4B Single uses 39.9\% fewer tokens at 16K on MATH-500 (88.2\% versus 88.6\%), but solves 21 rather than 25 AIME problems. The three-stage Tight policy solves only 13 at each limit. To test whether the rollout limit alone explains the gap, we repeat the 1.4B A5 schedule with 6,144 instead of 2,560 rollout tokens, keeping the reward fixed.

At the two shared evaluation limits, 4K and 8K, the longer training window adds six and five MATH solves relative to A5, but loses two and three AIME solves. At 16K the 6K-trained model scores 89.4\% on MATH and 28.33\% on AIME, compared with 88.6\% and 41.67\% for Base. We lack a 16K evaluation of the matched A5 run. Single differs in training schedule, so these data cannot isolate the effect of the training cap at 16K or establish a capacity limit.

\section{Does the pattern transfer?}
\label{sec:transfer}
\paragraph{Dense models and other tasks.}
Dense Qwen3-1.7B also uses fewer tokens after length shaping: on MATH-500 it gains 6.0 pp at 4K and loses 0.2 pp at 16K while saving 21.3\% and 27.0\%, respectively. On GSM8K, Ouro-2.6B Staged cuts mean length from 825 to 499 but gains only five answers out of 1,319. On 542 Python tasks it gains 13 net solves without code training. The corresponding paired score intervals include zero (Appendix~\ref{app:controls}). Shorter output is neither unique to recurrence nor a reliable proxy for a higher score.

\begin{table*}[t]
\centering\small
\setlength{\tabcolsep}{3pt}
\begin{tabular*}{\textwidth}{@{\extracolsep{\fill}}llrrrrrr@{}}
\toprule
 & & \multicolumn{2}{c}{Correct out of 60} & & & \multicolumn{2}{c}{Mean output tokens} \\
\cmidrule(lr){3-4}\cmidrule(lr){7-8}
AIME limit & Passes & Initial & Released & Wins/losses & Change (pp) & Initial & Released\\
\midrule
4K & 1 (bypass) & 36 & 39 & 9/6 & $+5.00$ & 2,799 & 2,729\\
 & 3 (trained) & 37 & 42 & 8/3 & $+8.33$ & 2,664 & 2,658\\
 & 5 & 36 & 41 & 8/3 & $+8.33$ & 2,667 & 2,686\\
\midrule
8K & 1 (bypass) & 46 & 46 & 0/0 & $0.00$ & 4,246 & 4,246\\
 & 3 (trained) & 47 & 47 & 3/3 & $0.00$ & 4,154 & 4,069\\
 & 5 & 43 & 42 & 2/3 & $-1.67$ & 4,156 & 4,220\\
\bottomrule
\end{tabular*}
\caption{\textbf{A frozen-backbone test on Qwen4-35B-A3B.} Initial versus released adapter at matched depth. The 4K rows use the AIME subset of the panel; 8K evaluates those problems separately. At one pass the adapter is inactive.}
\label{tab:adapter}
\end{table*}

\subsection{Updating only a recurrence adapter}
\label{sec:qwen}
Can a short-budget score improve without much compression? We freeze the Qwen4-35B-A3B mixture-of-experts backbone and update only the 12.8 million parameters connecting recurrent passes. The student takes three passes and an auxiliary readout takes five. We compare the released round-40 adapter to its supervised initialization \citep{titus} at each depth.

At 4K the adapter gains five AIME answers at both three and five passes. It saves six tokens per problem at three passes but writes 19 \emph{more} at five. Both contrasts have eight wins and three losses (exact McNemar $p=0.227$ each). At 8K neither depth improves the score (Table~\ref{tab:adapter}). At three passes, closed traces rise from 43 to 46, yet both policies solve 47 problems.

\paragraph{A built-in negative control.}
The one-pass decoder bypasses the adapter, yet its 4K AIME score changes by three answers net. On the full panel, 18 of 240 correctness labels change at one pass, compared with 16 at three and 13 at five. At 8K the one-pass runs agree in length and correctness. Batching and device layouts varied across runs. We cannot attribute these small gains solely to training or conclude that compression requires backbone updates.

\section{Related work}
\paragraph{Reasoning length.}
Written chains of thought expand context \citep{cot} and add redundant checks \citep{overthink}. Budget forcing edits decoding \citep{sone}; length rewards shape the policy \citep{kimi,dapo,o1pruner}. L1 conditions on a target budget \citep{lone}, \citet{arora2025} normalize length across correct rollouts per prompt, and ShorterBetter targets the shortest correct draw \citep{shorter}. We combine per-prompt normalization over closed verified traces with a fixed ramp. Our audit question applies to all of these methods: how can we locate gains without reusing the same baseline draw to group and score problems?

\paragraph{Recurrent computation.}
Some models replace written steps with continuous states \citep{coconut}; recurrent-depth models iterate a shared block per token \citep{ut,recur,ouro}. LoopRPT trains latent steps during pretraining \citep{looprpt}, STARS stabilizes depth extrapolation \citep{stars}, and adaptive decoders vary pass counts \citep{adaptive}. RLTT assigns credit across passes \citep{rltt}, whereas our main policy scores sequences at fixed depth. Removing a pass changes the predictor at every position, while ending early removes positions; neither identifies the computation behind an omitted step \citep{faith}.

\section{Conclusion}
Reusing a baseline attempt to group and score problems can reverse the sign of an apparent gain. With independent groups, the 110 problems that drive the sampled 4K accuracy gain account for only 28\% of the savings. At larger budgets, savings persist more reliably than score gains. We recommend holding out the baseline score, reporting both outcomes by group, and repeating the comparison at a larger limit with group membership fixed.

The choice of audit depends on what is available. With repeated samples, leave-one-out scoring costs no new generations. With only one greedy output, report the observed wins and losses as transitions. To make a claim about which \emph{problems} benefit, collect separate grouping draws or use labels defined before generation.

\section*{Limitations}
We have one run per recipe and no matched external training baseline. Intervals exclude training, selection and runtime variance. The panel overlaps MATH-500 and GSM8K and includes all AIME problems, so AIME results are exploratory. The seven-arm study covers only 1.4B; different training schedules confound comparisons by size.

The independent anchor covers one model pair and one dataset. Four draws give noisy labels. Answer verification can miss invalid reasoning, and shorter traces may be harder to audit. Token savings do not directly measure latency, especially across architectures and tokenizers.

\clearpage
{\small\raggedright\bibliography{references}}
\onecolumn
\appendix
\section{Evaluation protocol}
\label{app:eval}
\paragraph{Problem selection.}
The development panel contains 80 GSM8K problems \citep{gsm}, 20 from each of five MATH-500 levels, and 30 AIME problems each from 2024 and 2025. We used it to select checkpoints and decoding settings. On the remaining 400 MATH problems, the sampled 4K gain is 4.06 pp [2.26, 5.90]; the original and repeated greedy gains are $+4.00$ and $-0.25$ pp. This is a retrospective check, not a blind test. The opening examples are MATH items \texttt{algebra/661} and \texttt{number\_theory/598}.

\paragraph{Scoring.}
We ask for a step-by-step solution and a boxed answer. For Ouro and Qwen3, Math-Verify 0.8.0 checks text after the last \closemark{} or the whole response if the marker is absent. If a nonempty final span lacks a box but an earlier box exists, we allow full-response extraction. Parsing uses at most the last 20,000 characters. Empty spans and exceptions count as incorrect. In the original 4K MATH run, 23 of 94 capped Base responses and 11 of 49 capped Staged responses received credit. Section~\ref{sec:depth} reports the alternative that requires closure and termination below the limit.

\paragraph{Decoding and uncertainty.}
We use vLLM 0.11.2 \citep{vllm}, PyTorch 2.9.0 and Transformers 4.57.3 for Ouro and Qwen3. The original 4K Ouro-2.6B MATH run used four workers and an 8,192-token context. The repeat and longer runs used eight workers with 2,048 tokens beyond the output limit. We identify cap hits by the engine's length stop reason, or by exact output length in older records without stop reasons. We use distinct request seeds for all 6,000 sampled responses. For paired intervals we resample problem IDs with replacement 10,000 times (seed 2026), recomputing group means and savings shares before taking percentiles 2.5 and 97.5. Exact McNemar tests are two-sided and unadjusted for multiple comparisons.

\paragraph{Room for improvement.}
The frequent-hit group contains 259 of 296 Base errors in the sampled comparison. Under equal proportional error reduction, its expected contribution would be $(259/296)\times80=70$ of the 80 net additional correct draws. Its observed contribution is 82, an excess of 12 draws or 0.60 pp across 2,000 evaluations. This descriptive reference accounts for the unequal starting error counts; it does not identify a mechanism.

\section{Sensitivity to the grouping rule}
\label{app:checks}
For the single-draw anchor in Figure~\ref{fig:bias}a, each anchor response labels one copy of its problem. We score each copy with the difference between the two four-draw evaluation means. This gives 404 hit and 1,596 non-hit labels. Table~\ref{tab:thresholds} instead gives each problem a single label based on all four anchor draws. The choice of threshold changes group membership, not the evaluation responses.

\begin{table}[ht]
\centering\small
\begin{tabular*}{.94\textwidth}{@{\extracolsep{\fill}}lrrr@{}}
\toprule
Minimum hits & Frequent / infrequent & Frequent gain (pp) & Infrequent gain (pp)\\
\midrule
1 of 4 & 139 / 361 & $+15.47$ & $-0.42$\\
2 of 4 (primary) & 110 / 390 & $+18.64$ & $-0.13$\\
3 of 4 & 88 / 412 & $+20.74$ & $+0.42$\\
4 of 4 & 67 / 433 & $+22.76$ & $+1.10$\\
\bottomrule
\end{tabular*}
\caption{\textbf{MATH-500 at 4K, Ouro-2.6B.} Swapping the two Base streams at the primary threshold gives $+20.68$ and $+0.45$ pp. These checks reuse Staged draws and are not independent replications.}
\label{tab:thresholds}
\end{table}

\paragraph{Two different controls.}
The split-half check in Section~\ref{sec:results} holds anchor labels fixed and compares the last two Base evaluation draws with the first two. It measures sampling imbalance, not the reuse term in Eq.~\ref{eq:identity}. On the separate development panel, leaving out the labeling draw changes the below-limit estimate for Ouro-1.4B Tight from $-7.72$ to $-4.31$ pp $[-7.17,-1.52]$. The adjustment need not eliminate a loss.

\clearpage
\section{Training and checkpoint selection}
\label{app:train}
We freeze Ouro's exit gate and sample at temperature 1 and top-$p$ 0.95. Each continuation resets the optimizer, reference policy and prompt shuffle, so both 2.6B stages use the same 240 prompts. The 1.4B Single and DCSD runs start separately from Base. We report rounds 45 and 30, respectively, selected on the panel. Qwen3-1.7B uses the 1.4B Single settings without recurrence, evaluated at round 30.

\begin{table}[ht]
\centering\small
\setlength{\tabcolsep}{3pt}
\begin{tabular*}{\textwidth}{@{\extracolsep{\fill}}lrrrrrrrrr@{}}
\toprule
Run & Round & $P\times K$ & Cap & $L_0$ & $W$ & $\alpha/\beta$ & $r/u$ & LR & $\gamma$\\
\midrule
2.6B Single &30&$8\times6$&2,560&400&2,000&.25/.45&.20/.25&4&1.0\\
2.6B Staged &30&$8\times6$&2,048&300&1,300&.30/.55&.15/.20&4&0.5\\
\midrule
1.4B Single &45&$16\times8$&3,072&400&2,000&.25/.45&.20/.25&4&1.0\\
1.4B DCSD &30&$16\times8$&3,072&400&2,000&.25/.45&.20/.25&4&1.0\\
\midrule
1.4B Tight, stage 1 &30&$12\times6$&3,072&600&600&.35/.35&.30/.50&3&1.0\\
1.4B Tight, stage 2 &30&$12\times6$&2,560&300&1,500&.30/.55&.15/.20&5&0.5\\
1.4B Tight, stage 3 &30&$12\times6$&2,048&250&1,100&.30/.60&.10/.15&5&0.3\\
\midrule
1.4B A5 &30&$8\times6$&2,560&400&2,000&.25/.45&.20/.25&4&1.0\\
\bottomrule
\end{tabular*}
\caption{\textbf{Ouro training schedules.} Round counts restart at each stage. Cap limits rollout tokens. LR is in units of $10^{-6}$ and the reference coefficient $\gamma$ in $10^{-3}$. The long-rollout A5 control raises the cap to 6,144.}
\label{tab:schedule}
\end{table}

\paragraph{Reward variants.}
The seven arms share A5's training schedule, with four minibatches per round. A0 rewards correctness only. A1--A3 use $(\alpha,\beta)=(.25,0),(0,.45),(.25,.45)$ respectively, including all correct responses and using total length if unclosed. A4 and A5 apply the closure rule with $W=400$ and $2{,}000$. A6 adds depth-cross self-distillation (DCSD) to A5. Unlike the released 1.4B DCSD model, A6 uses eight prompts per round and a 2,560-token cap.

\paragraph{Policy update.}
For likelihood ratio $\rho$ to the pre-update policy and advantage $A$, we maximize $\min(\rho A,\clip_{[0.8,1.28]}(\rho)A)$ minus $\gamma\clip_{[0,10]}(\exp(d)-d-1)$, where $d=\clip_{[-10,10]}(\log p_{\rm ref}-\log p_\theta)$. We divide centered rewards by the population standard deviation plus $10^{-4}$. Tight stage 1 centers only and uses $r_{\max}=1.40$ rather than 1.35. We use AdamW, bfloat16 and gradient norm clipping at 1. Ouro DCSD adds $0.05\clip_{[0,10]}\KL(\bar p^{(8)}\|p^{(4)})$ per verified response token, with a detached teacher on the same prefix.

\section{Transfer evaluation}
\label{app:controls}
The 4K score changes from Ouro-2.6B Base to Staged have paired 95\% intervals of $[-0.53,1.29]$ pp on GSM8K (21 wins, 16 losses) and $[-0.19,4.98]$ pp on code (32 wins, 19 losses). We pool 164 HumanEval and 378 MBPP+ tasks \citep{human,mbpp,evalplus} with equal weight per task. HumanEval tries the standalone solution with common imports and then the supplied prefix plus the solution. MBPP+ includes an example assertion when available. Timeouts are five and eight seconds, respectively. These are internal comparisons, not leaderboard scores.

\section{Public code and models}
\label{app:release}
Training and evaluation scripts are available at \href{https://github.com/shibing624/selfloop-rl}{\texttt{github.com/shibing624/selfloop-rl}}. The three releases correspond to the following checkpoints:
\begin{itemize}
\item \href{https://huggingface.co/shibing624/SelfLoop-Ouro-2.6B}{\texttt{SelfLoop-Ouro-2.6B}}: Staged, round 30 of the second stage, without DCSD.
\item \href{https://huggingface.co/shibing624/SelfLoop-Ouro-1.4B}{\texttt{SelfLoop-Ouro-1.4B}}: DCSD at round 30, not ablation A6.
\item \href{https://huggingface.co/shibing624/SelfLoop-Qwen4-35B-A3B}{\texttt{SelfLoop-Qwen4-35B-A3B}}: round-40 adapter on frozen \href{https://huggingface.co/Qwen/Qwen4-35B-A3B}{Qwen4-35B-A3B}, initialized from \texttt{alesha\_v3} \citep{titus}, updating 12,812,288 entry/mixer parameters (layers 15, 19, 23, 27). Uses $4\times6$ rollouts, 4,096 cap (6,144 max sequence), $L_0=700$, $W=2{,}000$, $(\alpha,\beta)=(.35,.35)$, $(r,r_{\max},u)=(.55,1.35,.25)$, $\text{LR}=2\times10^{-5}$ ($10\times$ on gates), $\gamma=5\times10^{-3}$, and a five-pass DCSD readout (weight 0.05) for the three-pass student.
\end{itemize}

\end{document}